\documentclass[preprint,12pt]{elsarticle}

\usepackage{lmodern}
\usepackage{amsmath,amssymb}
\usepackage{booktabs}
\usepackage{graphicx}
\usepackage{float}
\usepackage{algorithm}
\usepackage{algpseudocode}
\usepackage{xcolor}
\usepackage{hyperref}
\usepackage{siunitx}

\journal{Neurocomputing}
\begin{document}

\begin{frontmatter}

\title{Cadence: bounded two-tempo recursive self-improvement in
language-model agents\tnoteref{t1,t2}}

\tnotetext[t1]{This work was supported by the Xiamen Natural Science
Foundation under Grant 3502Z202573319.}
\tnotetext[t2]{Preprint. Submitted to Neurocomputing.}
\cortext[cor1]{Corresponding author.}

%%% First (and only) author
\author[1]{Feifan Wang\corref{cor1}}
\ead{woodywff@aliyun.com}
\ead{wangfeifan@xit.edu.cn}
\ead[url]{https://orcid.org/0000-0002-9525-0656}

%%% Affiliation
\affiliation[1]{organization={School of Artificial Intelligence,
Xiamen Institute of Technology},
                addressline={No.\ 1251, Sunban South Road, Jimei District},
                postcode={361021},
                city={Xiamen},
                state={Fujian},
                country={China}}

\begin{abstract}
Recursive self-improvement in a language-model agent needs an explicit rule for
what the agent may rewrite and which test may accept the rewrite. We introduce
Cadence, a two-tempo architecture for this bounded form of recursive
self-improvement. A frozen language model acts through a persistent harness, the
software surrounding the model. Within a game, action code enters a skill library
only after a program check that the action is complete, and that library starts
empty in each game. Between games, a coach reads the execution trace and rewrites
a versioned playbook. The playbook sets the goal, strategy notes, decision menu
and Planner configuration. A local predicate admits a skill. A playbook revision
is promoted only when it strictly outscores an unchanged copy of the incumbent
on the same promotion world. The exam, the seeds and the promotion rule stay
outside the coach's edit scope. Model weights and the coach procedure also remain
fixed. An accepted playbook then governs the next round, so later rewrites start
from the strategy that survived the previous test. The contribution is to keep
the episode-local skill library, the persistent playbook and the promotion rule
as separate objects. On a
six-milestone Minecraft technology-tree benchmark, the selected playbook
averaged 4.88 recorded milestones over eight planned games, above 4.00 for the
initial playbook and 3.50 for a Voyager-style comparator. A planned game with
no analysable run is scored as zero.
\end{abstract}


\end{frontmatter}

\section{Introduction}
\label{sec:intro}

Recursive self-improvement (RSI) asks whether a system can change how it acts and use the
resulting behaviour to inform its next revision. The stronger historical conjecture is
that a machine could improve its own ability to design better machines~\cite{good1965};
formal accounts have considered self-rewrites justified by proofs of future
utility~\cite{godelmachines}. Recent surveys organize self-evolving agents by what
changes, when a change is applied, and how revisions are selected~\cite{selfevolving}.
Some systems rewrite agent code or the improvement procedure
itself~\cite{godelagent,sica,stop,dgm}; others adapt model weights from self-generated
edits~\cite{seal}. Language-model agents also offer a narrower empirical setting.
Prompts, goals, workflows, functional modules and executable skills can change while
model weights remain fixed~\cite{voyager,mipro,dspy,adas,aflow,awm}. Harness code and
prompt-level agent loops can likewise be searched or revised with the underlying model
held fixed~\cite{metaharness,rhi}. We call this surrounding software the \emph{harness}.
Here RSI refers to revising a persistent part of that harness, deploying the accepted
revision, and feeding new outcomes back into the revision process. The revision
procedure itself remains fixed; we do not test improvement of the mechanism that
generates revisions.

An action can pass a local check while a change to the overall strategy makes the agent
less effective. For example, an executable skill can reliably craft a tool, yet a
planner can invoke it when another action matters more. Intrinsic self-correction,
without an external check, need not improve a model's reasoning~\cite{huang2024}.
Reusing the same performance test to guide successive updates poses a further problem:
a candidate may improve on the selection world without transferring to a separate
world~\cite{reusableholdout}. A retained memory or successful action likewise needs a
later test in a reset world before it can be read as a reusable
capability~\cite{mcevobench}. The protocol therefore needs to specify which tests
evaluate a local action, which choose an incumbent, and which measure the selected
system after revision.

\begin{figure}[H]
\centering
\includegraphics[width=0.86\linewidth, height=0.60\textheight, keepaspectratio]{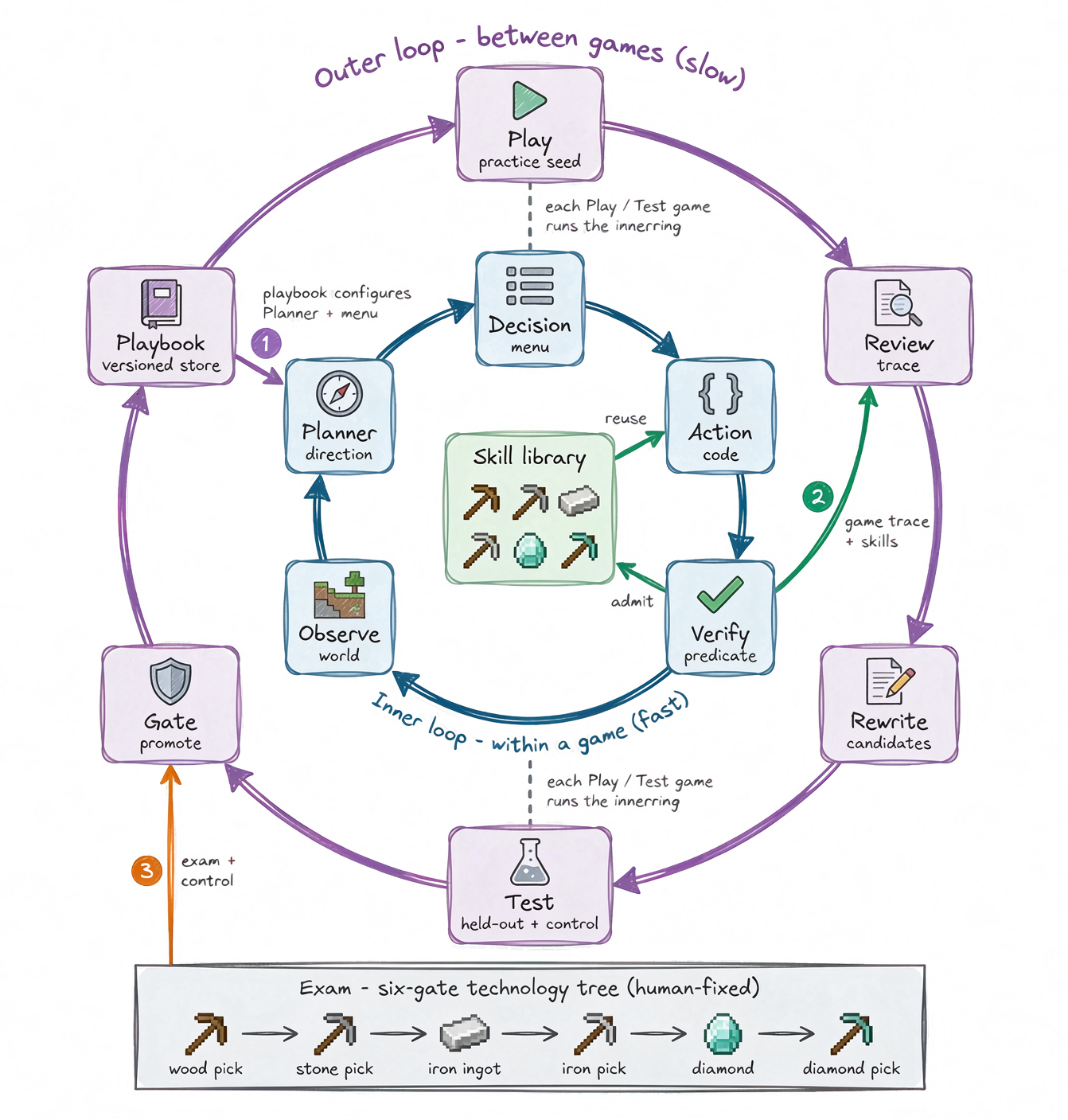}
\caption{\textbf{Cadence separates skill admission from playbook promotion.} The outer
loop (purple) rewrites a playbook from an execution trace and tests candidate revisions
against the unchanged incumbent on a shared promotion world. The inner loop (blue)
verifies each action before admitting its code to the skill library. Dashed callouts
indicate that each Play or Test game runs the inner loop. \textbf{1}, The playbook
configures the Planner and decision menu. \textbf{2}, The trace and admitted skills
inform Review. \textbf{3}, The six-milestone exam and the incumbent control determine
promotion. The bottom strip illustrates the technology tree; the exam scores recorded
inventory milestones, not an ordered crafting trace.}
\label{fig:framework}
\end{figure}

Cadence separates these tests in a controlled Minecraft benchmark
(Fig.~\ref{fig:framework}).

Within a game, a programmatic completion check determines
whether action code enters the \emph{skill library}. Between games, a \emph{coach} reads
execution traces and rewrites a versioned \emph{playbook} that defines the goal, strategy
notes, decision menu and Planner configuration. The best eligible candidate can replace
the incumbent only by beating an unchanged copy of it on the same promotion world.
The coach cannot edit the inventory-based exam or the promotion rule. The same-seed
comparison holds the starting world layout fixed, while separate evaluation seeds are
used to examine the resulting playbook.

The contributions of Cadence to bounded recursive self-improvement are
threefold.
\begin{enumerate}
\item What persists across games is the versioned playbook, not the skill
library. Verified actions accumulate in that library only within a game, and
the library starts empty when the next game begins.
\item A skill enters the library only after a local completion check. A
rewritten playbook is promoted only when it strictly outscores an unchanged
copy of the incumbent on the same promotion world.
\item The promotion rule, the exam and the seeds remain outside the coach's
edit scope. A playbook that passes the promotion test becomes the starting
point of the next round.
\end{enumerate}

The study asks whether a playbook selected under this rule records greater
progress than the initial playbook and a Voyager-style comparator on separate
evaluation seeds. In the recorded campaign, the selected playbook obtained more
recorded milestones and more full clears than both comparators. That lead belongs
to one selected revision, so the causal role of the promotion rule and any improvement
in the revision procedure remain open.

\section{Related work}
\label{sec:related}

\subsection{From action refinement to persistent skills}
Language-model agents can improve a local decision by revising what they have just
produced. ReAct grounds that revision in observations returned by the
environment~\cite{react}. Self-Refine uses model feedback to revise an output,
whereas Reflexion carries verbal feedback from one trial to the next~\cite{selfrefine,reflexion}.
These procedures change a trajectory, a plan or an answer. They do not, by
themselves, decide which change should persist as part of the agent after the
current episode has ended.

A second line of work stores experience so that later decisions can reuse it.
ExpeL extracts natural-language insights from earlier trajectories~\cite{expel}.
Agent Workflow Memory induces reusable routines and supplies them to subsequent
decisions~\cite{awm}. Minecraft has made this distinction especially visible,
because competence must survive long sequences of crafting and navigation.
MineDojo established a broad embodied benchmark for that setting~\cite{minedojo}.
Voyager then built an executable skill library through an automatically proposed
curriculum, execution feedback and verification~\cite{voyager}. Later systems
extended the same programme in different directions. Optimus-1 introduced hybrid multimodal memory, Odyssey assembled primitive and
compositional skills, and XENON revised dependency knowledge and action
knowledge~\cite{optimus1,odyssey,xenon}. MineEvolve turned execution feedback
into new skills and plan repairs~\cite{mineevolve}. SWE-agent further showed that the interface through
which an agent acts can itself determine task performance~\cite{sweagent}.

These studies establish that a persistent skill or memory can extend what an agent
is able to do. They leave a further theoretical distinction unresolved. A verified
local capability is not the same object as the strategy that decides when that
capability should be used. A skill may be correct and still be invoked at the wrong
point in a longer task. Cadence therefore retains within-game skill accumulation,
and it places strategy in a separately versioned playbook. Skill admission answers
whether an action is complete. Strategy revision answers whether the standing
policy of the agent should change. The two questions require different tests,
because success on the first does not license a change in the second.

\subsection{Search over agent scaffolds}
A complementary literature treats the surrounding agent program as the object of
search rather than as a fixed implementation. OPRO uses a language model to propose
candidates from previously scored attempts~\cite{opro}. DSPy compiles declarative
programs against a metric, and MIPRO extends that compilation to instructions and
demonstrations~\cite{dspy,mipro}. TextGrad propagates language-model feedback through
prompts and agent pipelines~\cite{textgrad}. Automated Design of Agentic Systems and
AFlow search over agent code or workflows and retain designs that perform well on
validation tasks~\cite{adas,aflow}. FunSearch and AlphaEvolve pair a frozen model
with an evaluator and accept a program only when the evaluator assigns it a higher
score~\cite{funsearch,alphaevolve}.

Self-referential systems go further and allow the improvement procedure itself to
change. The Darwin G\"odel Machine archives agents and tests code modifications by
execution~\cite{dgm}. STOP, G\"odel Agent and a self-improving coding agent make the
improver, the agent logic or the codebase editable~\cite{stop,godelagent,sica}. The
AI Scientist closes a related loop around ideas, experiments and reports~\cite{aiscientist}.
More recent harness studies restrict the editable surface while keeping the
underlying model fixed. RRSI constrains harness edits toward changes that are more
likely to transfer~\cite{rrsi}. Meta-Harness searches harness code from earlier
traces and scores~\cite{metaharness}. RHI revises a prompt-level specification of
the agent loop from its own revision history~\cite{rhi}.

Across these lines of work, the common theoretical problem is authorization. A
search procedure can propose a change, yet a separate rule must decide whether that
change becomes the agent's new standing configuration. If the revising process can
also rewrite the test that accepts the revision, improvement and the definition of
success cease to be distinguishable. Cadence narrows the editable object to a
strategic document. It keeps the runtime, the coach procedure and the promotion
rule fixed. The coach may rewrite the playbook, but it may not rewrite the test
that accepts the rewrite. This separation makes bounded recursive self-improvement
inspectable. What changed, and what authorized the change, remain distinct objects
of scientific record.

\subsection{Evaluation during iterative adaptation}
When the same test is reused to guide successive updates, success on that test
becomes weaker evidence about a new setting~\cite{reusableholdout}. A high score can
then reflect adaptation to the selection world rather than a transferable change in
the agent. Benchmarks that report accuracy alone can also hide cost, weak holdouts
and irreproducible evaluation practice~\cite{agentsmatter}. AlphaStar responded to
adaptive evaluation with a diverse training league and a separate test against
human opponents~\cite{alphastar}. MC-EvoBench resets the target world and allows
only a declared artifact to cross from a source run, so that later behaviour can be
audited apart from carried-over resources~\cite{mcevobench}.

Cadence adopts the same distinction between selection and later examination. The
promotion world is a validation test for a candidate playbook. It is not independent
evidence that the selected playbook will generalize. Separate evaluation worlds
provide that second test of the selected playbook. With few worlds and games, the
resulting comparisons are interpreted descriptively. This reading follows work on
few-run evaluation and on reporting uncertainty in language-model
evaluations~\cite{agarwal2021,miller2024}. The theoretical commitment of the design
is therefore modest and explicit. A selected revision may be compared with its
predecessor under a declared rule. That comparison does not, by itself, establish
that the selection rule caused the difference. Nor does it establish that the
revision procedure has itself improved.

\section{The Cadence framework}
\label{sec:framework}

\subsection{Overview and two-tempo evolution}
Cadence treats recursive self-improvement as a problem of authorized change.
The language model remains frozen, and what may change is a persistent part of
the harness. Every persistent change must pass a test that the changing agent
does not control. The architecture therefore separates two tempos of revision.
Within a game, a successful action may enter a skill library as soon as it has
been verified. Between games, the standing strategy may change only after a
candidate revision has been compared with the incumbent.

The framework distinguishes three objects that must not be collapsed into one.
The skill library stores verified action programs acquired during one game. The
playbook is the versioned strategic document that governs later choices. It specifies the goal, the
strategy notes, the decision menu and the Planner configuration. Each menu
option carries its own selection criterion, local goal and completion
predicate. The promotion rule is the authorization operator. It decides whether
a rewritten playbook may replace the incumbent and become the strategy of the
next round.

Three in-game roles execute the fast tempo. The Planner maintains a short plan
and a current focus. The decision selector chooses one option from the current
decision menu. A dedicated decision model makes that choice and returns only
the option name. The Action role writes executable code for the chosen option. A
coach executes the slow tempo by reading the execution trace, proposing
playbook revisions and submitting those revisions to the promotion rule. The
coach is not itself an object of revision, and its procedure remains fixed
while the playbook changes.

This division follows from the distinction drawn in the Introduction. A locally
verified action is evidence about one behaviour. It is not evidence that the
agent's overall strategy has improved. Conversely, a strategy revision can
change later behaviour even when the skill library is left untouched. Cadence
therefore refuses to let either tempo authorize the other. Skill admission
cannot promote a playbook, and playbook revision cannot admit an unverified
skill. Recursive improvement, if it occurs, is carried by the playbook that
survives promotion, rather than by an unrecorded change in the revising agent.

We write \(M\) for the frozen language model and \(C\) for the fixed coach.
A playbook \(p\) induces a decision menu \(\mathcal{A}(p)\). Each option
\(a\in\mathcal{A}(p)\) carries a completion predicate \(\phi_a\). The skill
library of the current game is \(S\). A run of playbook \(p\) on world \(w\)
is written \(r(p,w)\). Algorithm~\ref{alg:cadence} nests the in-game loop
inside the between-game loop.

\begin{algorithm}[H]
\caption{Cadence two-tempo revision.}
\label{alg:cadence}
\begin{algorithmic}[1]
\Require frozen model \(M\), coach \(C\), initial playbook \(p_1\),
  practice world \(w^{\mathrm{play}}\), promotion world \(w^{\mathrm{prom}}\),
  round budget \(K\)
\Ensure retained playbook \(p_{K+1}\)
\For{\(k=1,\ldots,K\)}
  \State \(\tau_k\leftarrow\) \Call{Play}{$M,p_k,w^{\mathrm{play}}$}
  \State \(\mathcal{C}_k\leftarrow C(p_k,\tau_k)\)
  \For{\(p'\in\mathcal{C}_k\cup\{p_k\}\)}
    \State \Call{Play}{$M,p',w^{\mathrm{prom}}$}
  \EndFor
  \State form \(\mathcal{E}_k\) by Eq.~\eqref{eq:eligible} and
    \(p_k^\star\) by Eq.~\eqref{eq:best}
  \State set \(p_{k+1}\) by Eq.~\eqref{eq:update}
\EndFor
\State \Return \(p_{K+1}\)
\Procedure{Play}{$M,p,w$}
  \State \(S\leftarrow\emptyset\)
  \For{each decision step \(t\) until the exam budget ends}
    \State observe \(o_t\) and refresh the Planner when required
    \State \(a_t\leftarrow\pi_{\mathrm{sel}}(o_t,z_t,p)\)
    \State \(c_t\leftarrow\pi_{\mathrm{act}}(o_t,a_t,p,S)\)
    \State execute \(c_t\), rewriting within the retry bound if execution fails
    \If{\(\phi_{a_t}(o_{t+1})=1\)}
      \State \(S\leftarrow S\cup\{c_t\}\)
    \EndIf
  \EndFor
  \State \Return the run record \(r(p,w)\)
\EndProcedure
\end{algorithmic}
\end{algorithm}

\subsection{Fast tempo: action, verification and skill admission}
The fast tempo asks whether the action completed the predicate attached to the
chosen option. At decision step \(t\) the agent observes \(o_t\), comprising
inventory, nearby surroundings, position and health. The Planner is refreshed
on a fixed schedule and after designated events, including death, repeated
failure and acquisition of a key item, and then holds a current plan \(z_t\).
The decision selector returns one menu option,
\begin{equation}
\label{eq:select}
a_t=\pi_{\mathrm{sel}}(o_t,z_t,p).
\end{equation}
The selector is a dedicated decision model and returns only the option name.
The Action role writes executable code from the observation, the chosen option,
the playbook and the current library,
\begin{equation}
\label{eq:act}
c_t=\pi_{\mathrm{act}}(o_t,a_t,p,S_t).
\end{equation}
If execution fails, the code may be rewritten a bounded number of times before
the step is closed.

Completion is decided by the predicate, not by the model's own report of
success. After execution the library is updated by
\begin{equation}
\label{eq:admit}
S_{t+1}
=
\begin{cases}
S_t\cup\{c_t\}, & \text{if }\phi_{a_t}(o_{t+1})=1,\\
S_t, & \text{otherwise.}
\end{cases}
\end{equation}
Only a verified action may be retrieved in a later step of the same game. Each
game begins with \(S_1=\emptyset\). Admitted skills therefore represent
competence acquired in that episode, rather than a strategy inherited from an
earlier game. The world remains paused while the agent deliberates. This
turn-based execution keeps the observation stable during planning and action
writing, so that verification refers to a declared state of the world.

The fast tempo can accumulate reusable actions, but it cannot revise the goal,
the menu or the Planner configuration. Those strategic objects belong to the
playbook. Keeping them outside the skill library prevents a locally successful
action from silently becoming a change in strategy. The admission test is
consequently local, immediate and conservative. It asks only whether the
executed action completed the predicate that justified its selection.

\subsection{Slow tempo: playbook revision and promotion}
The slow tempo asks whether a rewritten strategy should replace the strategy
that produced the latest trace. Between games the coach follows a fixed cycle
of play, review, rewrite, test and promotion. In round \(k\) the incumbent is
\(p_k\). Practice on world \(w^{\mathrm{play}}\) produces the trace
\(\tau_k=r(p_k,w^{\mathrm{play}})\). The coach then proposes a finite candidate
set \(\mathcal{C}_k=C(p_k,\tau_k)\). Each candidate, together with an unchanged
copy of \(p_k\), is run on the same promotion world \(w^{\mathrm{prom}}\). The
shared world holds the starting layout fixed. It does not remove variation in
model decisions or trajectories, so the comparison is controlled rather than
deterministic.

A candidate is eligible only if its promotion run ends without error.
Eligibility does not require completion of the full exam. The eligible set is
\begin{equation}
\label{eq:eligible}
\mathcal{E}_k
=
\bigl\{
p'\in\mathcal{C}_k
:
r(p',w^{\mathrm{prom}})\text{ ends without error}
\bigr\}.
\end{equation}
For a run \(r\), let \(m(r)\) be the number of recorded milestones and let
\(t(r)\) be the elapsed time of the last recorded milestone. A run with no
recorded milestone is assigned \(t(r)=+\infty\). The promotion score is the
lexicographically ordered pair
\begin{equation}
\label{eq:score}
s(r)=\bigl(m(r),-t(r)\bigr).
\end{equation}
If \(\mathcal{E}_k\) is nonempty, the highest-ranked eligible candidate is
\begin{equation}
\label{eq:best}
p_k^\star
=
\arg\max_{p'\in\mathcal{E}_k}
s\bigl(r(p',w^{\mathrm{prom}})\bigr).
\end{equation}
The incumbent is then updated by
\begin{equation}
\label{eq:update}
p_{k+1}
=
\begin{cases}
p_k^\star,
&
\text{if }\mathcal{E}_k\neq\emptyset
\text{ and }
s\bigl(r(p_k^\star,w^{\mathrm{prom}})\bigr)
>
s\bigl(r(p_k,w^{\mathrm{prom}})\bigr),
\\[0.4em]
p_k,
&
\text{otherwise.}
\end{cases}
\end{equation}
The operator in Eq.~\eqref{eq:best} ranks only the current eligible set. A tie,
or the absence of an eligible candidate, retains the incumbent. Strict
improvement is required because a noisy comparison should not replace a
standing strategy without evidence of gain. The accepted playbook then governs
the next round of play, and its trace becomes the evidence for the following
rewrite.

This promotion step is the recursive step of Cadence. Later revisions start
from the strategy that survived the previous test. Improvement, if it occurs,
is therefore carried by a persistent artifact rather than by an unrecorded
change in the coach. The coach procedure, the model weights and the promotion
rule remain fixed throughout. The coach also cannot edit the exam or reassign
the worlds used for practice, promotion and evaluation. Promotion is therefore
a selection rule applied to a declared strategy. It is not a licence for the
revising agent to redefine success.

\section{Experimental setup}
\label{sec:setup}

The experiments instantiate the framework on one technology-tree task.
The primary campaign runs the complete protocol. A transfer check uses a
second language-model backbone on a reduced schedule. The difference in
sample size is a design choice for that check, and it is not an execution
shortfall of the primary campaign. The purpose of the experiments is to examine
a selected playbook under a fixed evaluation rule. They are not designed to
estimate the causal effect of promotion, or the reliability of repeated
revision campaigns.

\subsection{Environment, exam and worlds}
The environment was Minecraft 1.19, run locally in peaceful mode with fixed
daytime, inventory retained on death and no free items. Each game began from a
reset world generated for that run. The skill library started empty and
accumulated only within that game. A decision step consisted of one menu
selection, followed by action writing, execution and completion checking. The
exam inspected inventory after each decision step and recorded a milestone on
first observation. The six milestones were the wooden pickaxe, the stone
pickaxe, the iron ingot, the iron pickaxe, the diamond and the diamond pickaxe.
Milestone recording did not require an ordered prefix of the technology tree.
A diamond pickaxe could be recorded even if an earlier inventory check had
missed the iron ingot.

Each game was allotted 45 decision steps and 6300\,s. Cadence also stopped a
game after eight successive decision steps that recorded no new milestone and
produced no inventory change. The time limit was checked before a new decision
step began, so a step already in progress could finish after that limit. A
further allowance of 600\,s covered termination after the nominal limit.
Reported durations are elapsed times to the end of the run. They are neither
the nominal time limit nor the time of the last milestone.

Three classes of world were kept separate throughout the campaign. A forest
world was used for practice before revision. A savanna world was used for
promotion of candidate playbooks. Four further worlds, with forest, taiga,
stony-shore and savanna biomes, were reserved for evaluation. A fifth
evaluation world was inspected and contributed no campaign games. The coach
could not edit the exam or reassign these worlds.

\subsection{Models, decoding and campaign parameters}
The primary experiments used Qwen4-Max as the frozen language model for
planning, action writing, coaching and, where required, the Voyager-style
roles. The transfer check used DeepSeek-V4.1-Flash. Language-model calls
within a game used temperature 0, whereas the coach
proposed playbook revisions at temperature 0.3. Cadence selected menu
options with the Alibaba Cloud Model Studio model
\texttt{decision-model}~\cite{modelstudioDecision}. The same decision
model was used in the primary campaign and in the transfer check.
Skill retrieval used the embedding model \texttt{text-embedding-v4}, and every
configuration received the same recipe knowledge extracted from the game data.

The recorded campaign used a small set of fixed parameters. A failed action
could be rewritten up to four times within one decision step. Each promotion
round proposed two candidate playbooks for comparison with the incumbent. The
initial playbook refreshed the Planner every three decision steps. The
selected playbook refreshed the Planner every two decision steps.
These values describe the recorded campaign and are not part of the definition
of the two tempos.

\subsection{Comparators, ablations and evaluation schedule}
The evaluation compared three standing configurations of the agent. Frozen
Cadence used the initial playbook throughout evaluation and is also called the
initial playbook below. Evolved Cadence used the playbook selected by the
recorded promotion campaign and is also called the selected playbook. The
Voyager-style comparator used the Voyager curriculum, critic and skill library
in the same environment, with the same recipe knowledge and without a
playbook. The first comparison holds the architecture fixed and changes only
the playbook. The second comparison contrasts two complete agent systems.

Two ablations were derived from the initial playbook, not from the
selected playbook. One ablation disabled the Planner, and the other replaced the dedicated
decision selector with the same language model used for the other in-game
roles. All other settings of the initial playbook were retained. These
variants test components of the initial configuration and describe that
starting configuration.

In the primary campaign, each of the three main configurations was scheduled
for two games on each of the four evaluation worlds. That complete protocol
planned eight games per arm. The transfer check used one game on each of the
forest, stony-shore and savanna worlds. No initial-playbook arm was scheduled,
so each transfer-check arm had three planned games. Each ablation used one game on
those same three worlds. Evaluation worlds were shared across configurations.
Repeated games are not independent samples of the revision process.

\subsection{Outcomes, planned games and analysis}
The primary outcomes were the number of recorded milestones, on a scale from
zero to six, and full completion of all six milestones. A scheduled evaluation
game was defined by configuration, world and repeat. After at most one further
attempt, each scheduled game contributed at most one analysable run. Primary
means and clears use every planned game as the denominator. A scheduled game
with no analysable run after the permitted second attempt is entered as zero
milestones and as a non-clear. In the primary campaign, the Evolved, Frozen and
Voyager-style arms each had eight planned games, of which seven contributed an
analysable run. The same scoring rule applies to the ablation arms in Figure 3.
The Planner-disabled arm had three planned games and three analysable runs. The
language-model selector arm had three planned games and two analysable runs. The
reported analysis is descriptive rather than inferential.

Each planned game without an analysable run was also allowed to take any
milestone score from zero to six. The resulting ranges describe the recorded
evaluation schedule. They serve as schedule bounds for that declared scoring
rule.

Secondary outcomes were run duration, including a summary restricted to full
completions, and recorded evaluation tokens. Token counts include language-model
input, language-model output and selector input for analysed games. They
exclude embeddings, unsuccessful attempts, and the practice, rewrite and
promotion work of the outer loop.

\section{Results and analysis}
\label{sec:results}

\subsection{The selected playbook leads both comparators}
\label{sec:res-main}

\begin{figure}[H]
\centering
\includegraphics[width=\linewidth,height=0.24\textheight,keepaspectratio]{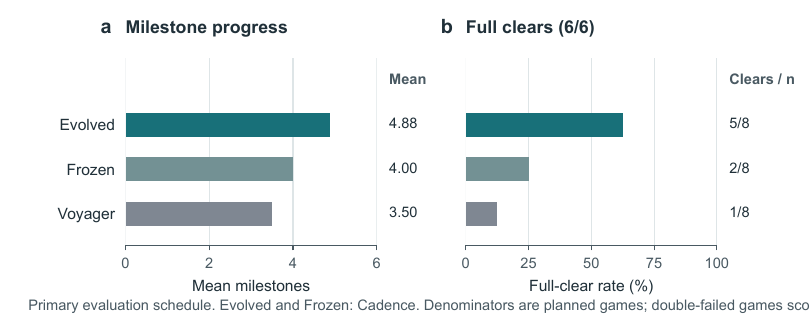}
\caption{\textbf{Milestone progress and full clears on the primary evaluation schedule.} \textbf{a}, Mean number
of the six inventory milestones recorded per planned game. \textbf{b}, Percentage
of planned games recording all six milestones, with exact clears and denominators.
Rows align the same configurations across the two panels. Each arm was scheduled
for eight games. A planned game with no analysable run is retained and entered
as zero milestones and as a non-clear.}
\label{fig:main}
\end{figure}

In the primary campaign, the selected playbook recorded more milestones than either
comparator. Its mean was 4.88 recorded milestones, compared with 4.00 for the
initial playbook and 3.50 for the Voyager-style comparator. These means use the
eight planned games in each arm. The same ordering held for full clears, at
5/8, 2/8 and 1/8 respectively (Fig.~\ref{fig:main}a,b and Table~\ref{tab:main}).
Seven games in each arm contributed an analysable run. The remaining planned
game in each arm is retained in the denominator and entered as zero milestones
and as a non-clear. The comparison with
the initial playbook isolates a change of strategy inside one architecture.
Frozen Cadence also accumulates skills within games, so the contrast is not
explained by skill accumulation alone. The comparison with the Voyager-style
comparator contrasts two systems rather than two playbooks of one system.
The comparison evaluates the selected playbook on the recorded schedule.

\begin{table}[ht]
\centering
\caption{\textbf{Outcomes by configuration on the primary evaluation schedule.} Mean recorded milestones, full
clears, and median recorded run duration with observed range. Each arm was scheduled
for eight games. The denominator for means and clears is the eight planned games.
A planned game with no analysable run is entered as zero milestones and zero
clears. Median and range are recorded run durations in minutes over the seven
analysable games. All analysable games, including non-clears, contribute to the
duration columns.}
\label{tab:main}
\small
\setlength{\tabcolsep}{3pt}
\begin{tabular}{@{}lrrrrrc@{}}
\toprule
Arm & Planned & Analysed & Milestones & Clears & Median (min) & Range (min) \\
\midrule
Evolved & 8 & 7 & 4.88 & 5/8 & 52.5 & 34.7--105.1 \\
Frozen & 8 & 7 & 4.00 & 2/8 & 105.2 & 34.4--110.3 \\
Voyager-style & 8 & 7 & 3.50 & 1/8 & 106.4 & 68.2--110.5 \\
\bottomrule
\end{tabular}
\end{table}

\subsection{Exploratory ablations lower progress on the initial playbook}
\label{sec:res-abl}

\begin{figure}[ht]
\centering
\includegraphics[width=\linewidth]{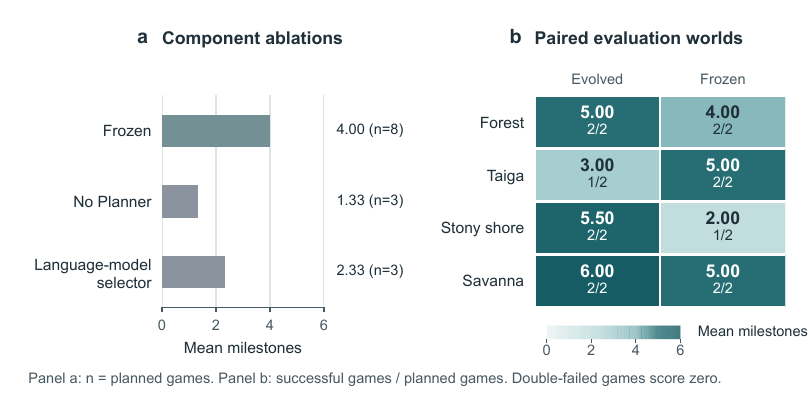}
\caption{\textbf{Component ablations and world-level outcomes.} \textbf{a}, Mean
milestones for the frozen reference and its two variants; planned-game counts are shown
beside the bars. Arms with fewer than eight planned games, No Planner (\(n=3\)) and the
language-model selector (\(n=3\)), are reported for directional reference.
\textbf{b}, Mean milestones for evolved and frozen
Cadence on the same four evaluation worlds. Each cell also shows successful games over
planned games. Both panels use the zero-to-six milestone scale. Every planned game is
retained, and a planned game with no analysable run is entered as zero milestones.}
\label{fig:ablation}
\end{figure}

In an exploratory check of three planned games, removing the
Planner reduced progress relative to the initial playbook. The Planner-disabled
variant averaged 1.33 milestones across its three planned games. The
language-model selector variant averaged 2.33 across its three planned games,
with the remaining planned game entered at the declared score of zero. The
initial playbook averaged 4.00 across eight planned games
(Fig.~\ref{fig:ablation}a and Table~\ref{tab:abl}). When the reference was
restricted to the same worlds and repeats, the initial-playbook mean was 4.67
for both comparisons. That matching follows the recorded schedule. The larger
numerical difference appeared when the Planner was removed. Both variants were
derived from the initial playbook, so the ablations describe strategic control
in the starting configuration.

\begin{table}[H]
\centering
\caption{\textbf{Component variants of the frozen initial playbook.} Means and full clears
retain every planned game. A planned game with no analysable run is entered as
zero milestones and as a non-clear. The frozen reference covers all four
evaluation worlds.}
\label{tab:abl}
\small
\begin{tabular}{@{}lrrr@{}}
\toprule
Variant & $n$ & Mean milestones & Full clears \\
\midrule
Initial playbook & 8 & 4.00 & 2/8 \\
Planner disabled & 3 & 1.33 & 0/3 \\
Language-model selector & 3 & 2.33 & 1/3 \\
\bottomrule
\end{tabular}
\end{table}

\subsection{World-level means on the recorded evaluation schedule}
\label{sec:res-seed}

The world-level analysis uses the same planned-game denominator as the pooled
means. Each world mean uses the two planned games for that arm. A scheduled
game with no analysable run after the permitted second attempt is entered as
zero milestones.

On the recorded schedule, the selected playbook recorded higher world means
than the initial playbook on forest, stony shore and savanna, with margins of
1.0, 3.5 and 1.0 milestones (Fig.~\ref{fig:ablation}b). On taiga, one
selected-playbook game double-failed and is scored as zero. Under that declared
rule, the initial playbook recorded 5.00 and the selected playbook recorded
3.00. That taiga interruption occurred at the environment and launch layer,
including connection, port and process-start failure. Interruptions of this
kind are treated here as engineering stops of the evaluation run, distinct from
an unfinished exam. The pooled schedule mean remains the primary comparison
(Section~\ref{sec:res-attr}).

\subsection{Recorded run duration and token use}
\label{sec:res-eff}

\begin{figure}[H]
\centering
\includegraphics[width=0.90\linewidth]{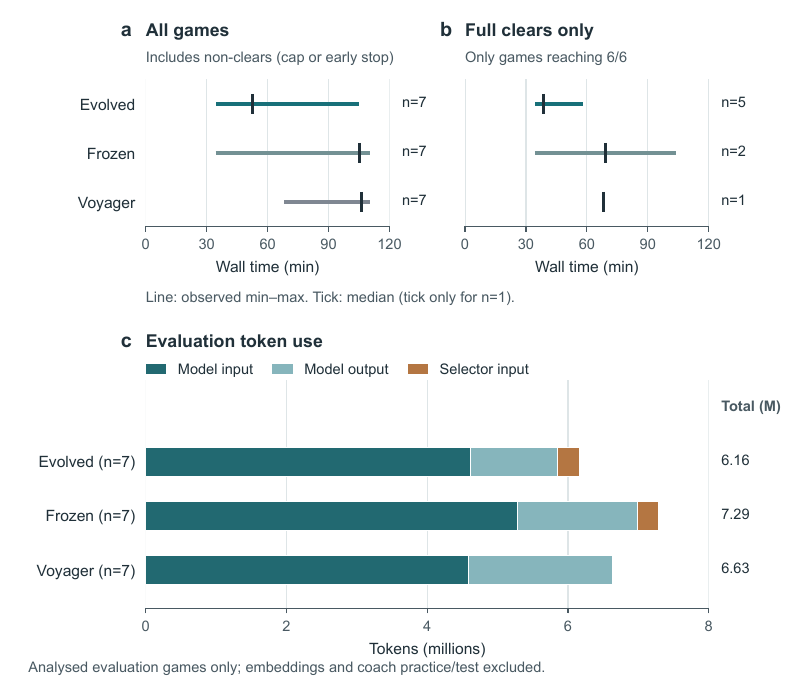}
\caption{\textbf{Recorded duration and evaluation token use.} \textbf{a}, Run-end
duration for all analysed evaluation games. \textbf{b}, The same measure for full clears
only. Ticks show medians and lines span the observed minimum and maximum, not
confidence intervals; one observation is shown as a tick alone. \textbf{c}, Tokens
summed across analysed evaluation games, with language-model input,
language-model output and selector input distinguished. Failed attempts, embeddings
and playbook evolution are excluded. Transfer-check token totals are reported separately
in Section~\ref{sec:res-transfer}.}
\label{fig:efficiency}
\end{figure}

Median run durations were 52.5, 105.2 and 106.4\,min for the
selected playbook, the initial playbook and the Voyager-style comparator
(Fig.~\ref{fig:efficiency}a). These durations combine completed exams with other
stopping events. Among games that completed the exam, the selected-playbook median was 38.5\,min
over five games and the initial-playbook median was 69.1\,min over two games.
The single Voyager-style completion took 68.2\,min
(Fig.~\ref{fig:efficiency}b). The all-games and full-clear summaries describe
different recorded subsets of the evaluation schedule.

The selected and initial configurations used 4.61 and 5.29 million
language-model input tokens, respectively, in seven analysed games each. The
corresponding selector-input totals were 0.32 and 0.31 million
(Fig.~\ref{fig:efficiency}c and Table~\ref{tab:prov}). These totals cover
language-model and selector tokens from analysable evaluation games.

\begin{table}[H]
\centering
\caption{\textbf{Playbooks and recorded token totals.} Token counts are in
millions over analysed evaluation games. The Voyager-style comparator uses no playbook.}
\label{tab:prov}
\small
\begin{tabular}{@{}llrrr@{}}
\toprule
Configuration & Playbook & Input & Output & Selector \\
\midrule
Evolved & Selected & 4.61 & 1.24 & 0.32 \\
Frozen & Initial & 5.29 & 1.69 & 0.31 \\
Voyager-style & --- & 4.58 & 2.05 & 0.00 \\
No Planner & --- & 1.02 & 1.02 & 0.11 \\
Language-model selector & --- & 1.55 & 0.39 & 0.00 \\
\bottomrule
\end{tabular}
\end{table}

\subsection{Playbook provenance of the evaluated configurations}
\label{sec:res-prov}

Each evaluated Cadence configuration used one playbook
(Table~\ref{tab:prov}). The selected playbook was revised from the
initial playbook. The recorded changes include bounded descent stages, an
underground repair kit, and Planner refresh every two decision steps rather
than every three. These changes illustrate the kinds of revision the coach can
make. The selected playbook is reported as one revised strategy.

Every analysed game with the selected playbook can be tied to that
playbook.

\subsection{Planned-game accounting for the primary evaluation schedule}
\label{sec:res-attr}

The primary evaluation schedule comprised 30 planned games, of which 26
contributed an analysable run. The four remaining planned games stay in the
declared denominators. They were the selected playbook on the taiga world, the
initial playbook and the Voyager-style comparator on the stony-shore world, and
the language-model selector on the forest world. The attempt record contains 18
further attempts after an initial unsuccessful run: eight on stony shore, five
on taiga, three on savanna and two on forest. These attempt counts describe the
recorded evaluation schedule.

The reported means enter each such planned game at the declared score
of zero (Table~\ref{tab:attr}). Each such score may instead take any value from
zero to six. Under that schedule bound, the selected-playbook mean is at least
$39/8$. The corresponding upper bounds are $38/8$ for the initial playbook and
$34/8$ for the Voyager-style comparator. The pooled lead of the selected
playbook holds throughout these bounds.

\begin{table}[H]
\centering
\caption{\textbf{Planned-game means and schedule bounds.} The reported
mean and cleared fraction enter a planned game with no analysable run as zero.
The upper bound assigns those games six. These are bounds over the recorded
schedule.}
\label{tab:attr}
\small
\begin{tabular}{@{}lrrrc@{}}
\toprule
Arm & Analysed & Clears & Mean & Mean bounds \\
\midrule
Evolved & 7/8 & 5/8 & 4.88 & 4.88--5.63 \\
Frozen & 7/8 & 2/8 & 4.00 & 4.00--4.75 \\
Voyager-style & 7/8 & 1/8 & 3.50 & 3.50--4.25 \\
No Planner & 3/3 & 0/3 & 1.33 & 1.33--1.33 \\
Language-model selector & 2/3 & 1/3 & 2.33 & 2.33--4.33 \\
\bottomrule
\end{tabular}
\end{table}

\subsection{Transfer check after a change of language-model backbone}
\label{sec:res-transfer}

The transfer check asks a directional transfer question. After the
language-model backbone is changed, the check records whether a selected
playbook records more milestones than the Voyager-style comparator. The
schedule used three evaluation worlds and one game on each world and arm. No
initial-playbook arm was run. Each arm was therefore scheduled for three games.

This campaign shows both outcomes of the promotion rule.
In the first round, the best eligible candidate recorded four milestones and
the incumbent recorded six, so the incumbent was retained. In the second
round, the candidate recorded six milestones against the incumbent's four and
was selected. This record shows retention as well as replacement on the
second backbone.

The transfer check used three planned games in each arm. Table~\ref{tab:deepseek}
reports the analysable-game summary.

\begin{table}[H]
\centering
\caption{\textbf{Transfer check on a reduced evaluation schedule.} The schedule used the
forest, stony-shore and savanna worlds, with one planned game per world and arm.
No initial-playbook arm was run. Each arm was scheduled for three games. The selected
playbook contributed two analysable games, and the Voyager-style comparator
contributed three. Median and range are recorded run durations in minutes.}
\label{tab:deepseek}
\small
\setlength{\tabcolsep}{3.5pt}
\begin{tabular}{@{}lrrrrrc@{}}
\toprule
Arm & Planned & Analysed & Milestones & Clears & Median & Range \\
\midrule
Selected & 3 & 2 & 6.00 & 2/2 & 72.9 & 57.3--88.5 \\
Voyager-style & 3 & 3 & 4.33 & 0/3 & 75.8 & 75.0--77.8 \\
\bottomrule
\end{tabular}
\end{table}

The selected playbook recorded 6.00 across two analysable games, and the
Voyager-style comparator recorded 4.33 across three. The selected playbook
completed both analysable games, and the comparator completed none of its
three games. One selected-playbook game on the savanna world contributed no
analysable run after the permitted second attempt. These counts describe the
reduced three-world schedule.

The analysed transfer-check games used 1.00 and 1.83 million language-model input
tokens for the selected playbook and the Voyager-style comparator. The
corresponding output totals were 0.86 and 1.47 million, and the selector-input
totals were 0.03 and 0.00 million. The companion planned-game summary enters
the remaining selected-playbook game at the declared score of zero and gives
4.00. Both summaries are reported for this reduced schedule. The check asks
whether the selected-playbook ordering is also observed after the
language-model backbone is changed.

\section{Discussion}
\label{sec:discussion}

The central claim of Cadence is architectural. Bounded recursive
self-improvement becomes inspectable when three objects are kept apart. The
first object is the local competence that may accumulate within a game and
does not itself become the strategy of the next game. The second is the
playbook that may be rewritten between games. The third is the rule that
decides whether a rewritten playbook may persist. Skill libraries, memory
systems and scaffold search have each advanced one of these
objects~\cite{voyager,awm,adas,metaharness}. Cadence keeps their tests
separate, so that a verified action, a proposed playbook and an authorized
revision remain distinct events.

The recorded campaign supports a statement about a selected playbook under a
declared protocol. In the primary campaign, the selected playbook recorded more milestones
than the initial playbook and the Voyager-style comparator across the pooled
evaluation schedule, including when a planned game with no analysable run is
scored as zero and under the upper schedule bounds. That comparison concerns one revised
artifact, evaluated with a fixed exam, shared worlds and a declared promotion
rule.

The two tempos give this separation a functional interpretation. Fast skill
admission keeps reusable competence tied to a program check, and that
competence remains local to the game. Slow playbook promotion keeps a proposed
playbook provisional until it has strictly outscored an unchanged copy of the
incumbent on the promotion world. An accepted playbook then governs the next
round of play, so later rewrites start from the strategy that survived the
previous test.

The initial-playbook ablations are consistent with the importance of strategic
control inside the starting configuration, especially the Planner. They
describe components of that initial configuration and sit beside the later
comparison between the selected playbook and its initial version.

Taken together, the architecture and the recorded comparison support studying
persistent strategy revision apart from local skill acquisition. World-level
means, the transfer check, run duration and evaluation token
use are reported with the primary results. The evidence comes from
one technology-tree benchmark in one environment. Within that recorded setting,
Cadence provides a bounded procedure in which the episode-local skill library,
the persistent playbook and the rule that authorizes revision remain separate.

\section{Conclusion}
\label{sec:conclusion}

Cadence formulates bounded recursive self-improvement as authorized change in a
language-model agent. The formulation separates three objects that are easily
conflated: episode-local competence, the persistent playbook, and the rule that
licenses a change of strategy. Verified skills may accumulate within a game and
are not carried forward as the next strategy. A rewritten playbook persists
only after a fixed promotion test against the incumbent. The exam, the
worlds and the promotion rule remain outside the coach's edit scope, so the
object of revision and the rule that accepts revision stay distinct.

In the recorded primary campaign, the selected playbook scored higher than
both the initial playbook and the Voyager-style comparator. That evidence
supports studying persistent strategy revision apart from local skill
acquisition. The theoretical point is correspondingly precise. A language-model
agent can be given a bounded form of recursive self-improvement when the test
that accepts a revision is kept outside the revision itself.

\section*{CRediT authorship contribution statement}
\textbf{Feifan Wang:} Conceptualization, Methodology, Software, Investigation, Data
curation, Formal analysis, Visualization, Writing -- original draft, Writing -- review
\& editing, Funding acquisition.

\section*{Declaration of competing interest}
The authors declare that they have no known competing financial interests or personal
relationships that could have appeared to influence the work reported in this paper.

\section*{Declaration of Generative AI and AI-assisted technologies in the writing process}
During the preparation of this work the authors used a large-language-model assistant to
help draft and revise prose and to generate figure plotting code. The authors reviewed and
edited all content and take full responsibility for the content of the publication.

\section*{Data availability}
The per-game outcomes supporting the findings are reported in the tables and
figures of this preprint. The statistical figures are generated from those
tabulated records. Attempt records and per-step traces are available from the
corresponding author on reasonable request.

\section*{Code availability}
The Cadence harness, exam definition, starting playbook and run scripts are
available at \url{https://github.com/woodywff/cadence}.

\section*{Acknowledgements}
This work was supported by the Xiamen Natural Science Foundation under Grant
3502Z202573319.

\begingroup
\raggedright
\bibliographystyle{elsarticle-num}
\bibliography{refs}
\endgroup

\end{document}